\documentclass[letterpaper]{article}
\usepackage{aaai2027}
\usepackage[hyphens]{url}
\usepackage{graphicx}
\usepackage{natbib}
\usepackage{caption}
\usepackage{algorithm}
\usepackage{algorithmic}
\usepackage{newfloat}
\usepackage{listings}
\DeclareCaptionStyle{ruled}{labelfont=normalfont,labelsep=colon,strut=off}
\usepackage{booktabs}
\usepackage{amsmath}
\usepackage{amssymb}
\usepackage{amsthm}
\usepackage{tcolorbox}
\tcbuselibrary{skins,breakable}
\definecolor{ledblue}{HTML}{17438A}\definecolor{boxbg}{HTML}{EEF3FA}
\definecolor{prfrule}{HTML}{C4C2BC}\definecolor{promptbg}{HTML}{F6F6F4}
\tcbset{thmbox/.style={enhanced,breakable,colback=boxbg,colframe=ledblue,boxrule=0pt,leftrule=1.5pt,
  arc=0pt,outer arc=0pt,left=5pt,right=5pt,top=3pt,bottom=3pt,before skip=6pt,after skip=6pt},
  prfbox/.style={enhanced,breakable,colback=white,colbacktitle=boxbg,colframe=ledblue!35,boxrule=0pt,leftrule=0.8pt,
  arc=0pt,outer arc=0pt,left=5pt,right=2pt,top=1pt,bottom=1pt,before skip=4pt,after skip=8pt}}
\newtcolorbox{promptbox}[1]{enhanced,breakable,title={#1},fonttitle=\footnotesize\bfseries,coltitle=black,
  colbacktitle=prfrule!45,colback=promptbg,colframe=prfrule,boxrule=0.4pt,arc=1pt,left=4pt,right=4pt,
  top=2pt,bottom=2pt,toptitle=1pt,bottomtitle=1pt,before skip=5pt,after skip=5pt,
  fontupper=\footnotesize\ttfamily\raggedright}
\usepackage{array}
\usepackage{colortbl}
\definecolor{prembg}{HTML}{DCE6F4}
\definecolor{depbg}{HTML}{EEF3FA}
\definecolor{ink2}{HTML}{52514E}
\newtcolorbox{examplebox}[1]{enhanced,breakable,sidebyside,sidebyside align=top,righthand width=0.60\linewidth,sidebyside gap=5mm,title={#1},fonttitle=\footnotesize\bfseries,coltitle=black,
  colback=white,colbacktitle=boxbg,colframe=ledblue!35,boxrule=0.4pt,arc=1pt,left=4pt,right=4pt,top=2pt,bottom=2pt,
  before skip=4pt,after skip=4pt,fontupper=\footnotesize}
\newtheorem{theorem}{Theorem}
\newtheorem{lemma}{Lemma}
\newtheorem{corollary}{Corollary}
\newtheorem{definition}{Definition}
\newcommand{\IN}{\textsf{IN}}
\newcommand{\OUT}{\textsf{OUT}}
\newcommand{\desc}{\mathrm{desc}}
\tcolorboxenvironment{definition}{thmbox}
\tcolorboxenvironment{theorem}{thmbox}
\tcolorboxenvironment{lemma}{thmbox}
\tcolorboxenvironment{corollary}{thmbox}
\tcolorboxenvironment{proof}{prfbox}

\title{Keep the Receipts: A Justification Ledger Helps Open LLMs Approach Frontier Performance on Dialogue Revision}
\author{Sanjay Raghavendra\corresponding, Zefang Liu, Kushal Chawla, Sangwoo Cho, Shi-Xiong Zhang, Sambit Sahu}
\affiliations{Capital One\\
sanjay.raghavendra@capitalone.com}
\copyrighttext{Accepted at the AAAI-27 Workshop on Neuro-Symbolic AI in Large Foundation Models (NeSy-FM).}

\begin{document}
\maketitle

\begin{abstract}
Users change their minds. If a user moves a bus trip from March 3 to March 5, an assistant must update the bus, drop or update the hotel check-in and the concert date that copied the old date, keep everything else, and stay correct if the user later brings the original date back. We introduce SGD-RA (Schema-Guided Dialogue, revision-augmented), 1{,}065 such revisions built from the Schema-Guided Dialogue (SGD) dataset, whose gold states a symbolic operator computes, and we score every turn with every-turn joint goal accuracy (JGA). Out of the box, Opus-4.6 and Sonnet-4.5 find the changed value in 74-81\% of test items but return the right state in only 9-11\%. Following a neuro-symbolic division of labor, we split the work: a large language model (LLM) reports the one slot each user turn sets, and a justification ledger, a symbolic truth maintenance system, keeps the receipts, a record of why each belief holds, so it can retract and restore the beliefs a change touches. We optimize every prompt, flat and ledger alike, with the prompt optimizer GEPA under one budget. With the ledger, four open models with thinking disabled or at default effort come within 0.021 JGA of tuned Opus-4.6 on single revisions when given an oracle note naming the dependent slots, and GPT-OSS-120B ties it on restate-then-revert conversations, which test the benchmark's dependency rule. On single revisions, the ledger beats a model's own tuned flat prompt significantly only for Gemma-26B and GPT-OSS-120B. On restate-then-revert, tuned flat prompts alone leave three of the four open models up to 0.32 behind tuned Opus-4.6, and the ledger adds 0.08-0.24 JGA for them. The ledger's extractor also writes 4-52$\times$ fewer output tokens than a flat prompt per restate-then-revert conversation. Our claims cover value copies that a schema can declare: with links that the LLM infers itself, the open models' ledgers reach only 0.33-0.71 JGA on single revisions. We will release SGD-RA and the ledger code.
\end{abstract}

\section{Introduction}

A travel assistant keeps a belief state, the slot values it has collected, such as the bus date and the hotel check-in, and later bookings read their parameters from it. Users change their minds. When a user who booked a bus, a hotel, and a concert for March 3 says ``actually, I need the bus on March 5'', the assistant must change that premise, retract every belief that copied the old date (the hotel check-in and the concert date), and keep every belief that did not (the party size). The AGM (Alchourr\'on-G\"ardenfors-Makinson) theory of belief revision calls this minimal change \citep{agm1985}. The assistant must also stay correct afterwards: if the user then sets the concert to March 5 and moves the bus back to March 3, the dependency rule returns hotel check-in to March 3 and keeps the concert on March 5.

Agents built on large language models (LLMs) keep this state flat: they regenerate or edit the whole state each turn, and the state records values without recording why each value holds. We measure the consequence on SGD-RA (Schema-Guided Dialogue, revision-augmented), a benchmark of 1{,}065 revisions built from the Schema-Guided Dialogue (SGD) dataset \citep{rastogi2020}, whose gold state a symbolic operator computes. Out of the box, Opus-4.6 and Sonnet-4.5 find the revised value in 74-81\% of test items, yet a prompt that states the retraction rule returns the right state in only 9-11\%. Given an oracle note that names the dependent slots, they still get some turn wrong in 40-56\% of conversations in which the user restates a dependent and then reverts the revision.

\begin{figure*}[t]
\centering
\includegraphics{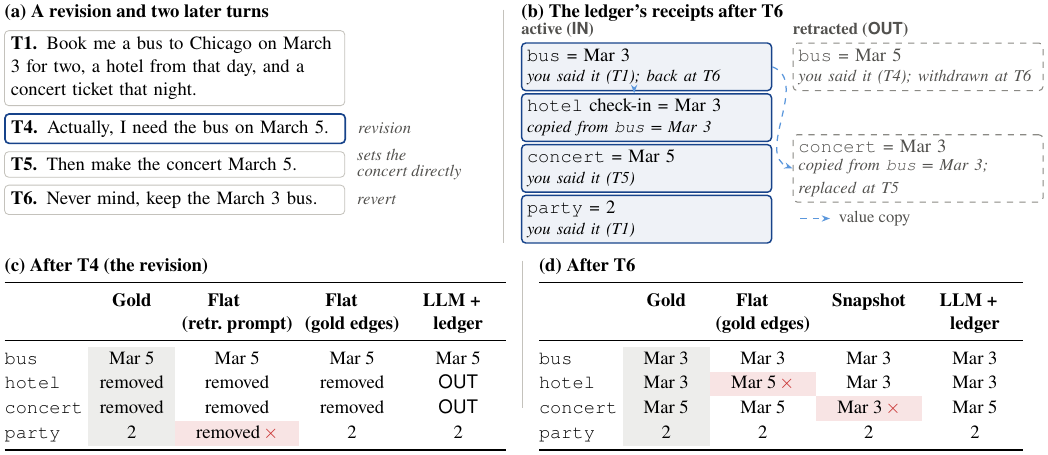}
\caption{\textbf{The ledger keeps a receipt for every belief, so later turns stay right.} An illustrative conversation written in SGD-RA's format, outside the benchmark. (a)~T4 revises the bus date; the hotel check-in and the concert copied it, and the party size did not. T5 sets the concert directly, and T6 withdraws the revision. (b)~After T6, each belief carries its receipt: the hotel check-in returns because the date it copied returned, and the concert stays on March 5 because the user set it. (c)~After T4, a flat model with the retraction prompt and no note also drops the party size. (d)~After T6, Flat (gold edges) leaves the hotel at March 5, having copied the concert change at T5, and a snapshot (the state saved before the revision) moves the concert back to March 3; the ledger is right. Shaded columns are the gold state, red cells mark errors, and \textsf{OUT} marks a belief the ledger retracted.}
\label{fig:overview}
\end{figure*}

We separate the two jobs, a neuro-symbolic division of labor. \emph{Neural extraction}: at every turn, an LLM reports only the slot the user's message sets. \emph{Symbolic history}: a justification ledger, a justification-based truth maintenance system \citep{doyle1979}, keeps a receipt for each belief, the user turn or the beliefs that justify it, and relabels the graph after each extraction. A belief is \IN{}, part of the active state, while it has a valid justification; it goes \OUT{} when it loses its last one and returns \IN{} when that justification returns. The extractor's job is small, so a small model can do it. Figure~\ref{fig:overview} traces one conversation and the ledger's receipts.

A fair comparison needs strong baselines, so we optimize every prompt with GEPA (Genetic-Pareto), a reflective prompt optimizer \citep{agrawal2025gepa}, under one budget, the flat revisers included. Optimized, Opus-4.6 and Sonnet-4.5 keep the state right in 96-98\% of the later-turn conversations: the frontier models apply the dependency rule once a prompt states it operationally. The question is then whether open models with thinking disabled or at default effort, which cost less to serve, can. With tuned flat prompts, three of the four we test trail tuned Opus-4.6 by up to 0.32 in joint goal accuracy (JGA) on restate-then-revert. With the ledger, three come within 0.033 on restate-then-revert, and Llama-70B trails by 0.084. With the dependency note, every ledger-based open model comes within 0.021 JGA of tuned Opus-4.6 on single revisions, a gap of at most 7 of the 334 test items.

\textbf{Contributions.}
\begin{itemize}
\item \textbf{Benchmark.} SGD-RA, which we will release, with every-turn JGA, a score that requires the right state after every user turn. It shows that frontier models find revisions but miss their consequences, and that prompt optimization recovers the benchmark's dependency rule as an explicit string-match test.
\item \textbf{Method.} A one-slot LLM extractor feeding a justification ledger. Under an acyclicity condition that the pipeline meets by construction, its labeling is unique and computable in one topological pass. Given edges equal to the dependency network, it reproduces the gold operator $\Gamma$ (Definition~\ref{def:gold}), its inverse, and restated dependents.
\item \textbf{Evidence.} With every prompt optimized, four open models with the ledger come within 0.021 JGA of tuned Opus-4.6 on single revisions with the dependency note, and GPT-OSS-120B ties it on restate-then-revert. On restate-then-revert, the ledger adds 0.08-0.24 JGA over the tuned flat prompts of three open models; Gemma-31B's tuned flat prompt is within 0.02 of its ledger. Without the note, the ledger adds 0.08-0.20 for Gemma-26B, Gemma-31B, and Llama-70B. These gains rest on links that match values literally, the same rule that generates SGD-RA's gold; with links that the LLM infers from the dialogue, the four open models' ledgers reach 0.33-0.71 JGA on single revisions (Appendix~\ref{app:full}, Table~\ref{tab:discovery}).
\end{itemize}

We study revision under \emph{declarable} structure, value-copy dependencies that a schema or a developer could state in advance, and leave structure inference open.

\section{Related Work}
\label{sec:related}

\textbf{Dialogue state tracking (DST).} Trackers moved from classifiers over fixed ontologies \citep{mrksic2017,budzianowski2018} to schema-driven and generative models that emit the state each turn \citep{rastogi2020,lee2021,hu2022}; SGD-X shows they generalize poorly under schema changes \citep{lee2022sgdx}. Slot carryover \citep{naik2018carryover} and the coreference annotations of MultiWOZ~2.3 \citep{han2021multiwoz23} model the cross-service value copies that SGD-RA revises, and SOM-DST (Selectively Overwriting Memory for DST) \citep{kim2020som}, a trained model, rewrites only the slots it selects; our Flat (diff) baseline (Section~\ref{sec:exp}) prompts an LLM to output a similar set of edits without training. SMCalFlow \citep{andreas2020dataflow} represents a dialogue as a dataflow graph that grows each turn and handles a revision with a meta-computation that builds a modified copy of an earlier computation. The ledger instead records why each belief holds, so a revision retracts the beliefs derived from the old value and a revert restores them.

\textbf{Belief revision and knowledge editing in LLMs.} \citet{wilie2024} and AGM-Bench \citep{agmbench2026} show that LLMs violate rational revision, and \citet{huang2024} find that self-correction without external feedback rarely helps. Knowledge editing changes facts inside model weights \citep{meng2022rome}, and ripple-effect benchmarks show that edits miss the facts that depend on the edited one \citep{cohen2024ripple,zhong2023mquake}. We study the same dependency problem in an agent's external state, where a ledger can enforce a declarable structure.

\textbf{Prompt optimization.} DSPy (Declarative Self-improving Python) compiles LLM pipelines and optimizes their prompts against a metric \citep{khattab2024dspy}, and GEPA evolves prompts from textual feedback on a few rollouts \citep{agrawal2025gepa}. We use GEPA as a control: it gives every arm, flat and ledger, its best prompt under the same budget, so the comparison isolates the architecture.

\textbf{Agent memory and symbolic reasoning with LLMs.} Agent memories store natural-language records, step-level state, or temporal knowledge graphs that invalidate outdated edges \citep{park2023,shinn2023,packer2023memgpt,wang2026samem,rasmussen2025zep}. Temporal knowledge-graph memories such as Zep invalidate a superseded fact but do not retract or restore the facts derived from it. Undo in collaborative editors \citep{prakash1994undo} records what an operation changed, and data provenance \citep{buneman2001provenance} records why a value holds; our undo-log baselines follow the first, and the ledger's justifications are a form of the second. Logic-LM, SatLM, and LINC translate a problem into a formal language and call a solver once \citep{pan2023logiclm,ye2023satlm,olausson2023linc}. Truth maintenance systems \citep{doyle1979,dekleer1986} and iterated revision \citep{darwiche1997} supply the label semantics we use. We contribute the measurement that separates detection, structure, and history, and the division of labor that follows from it: the LLM extracts each turn, and the ledger keeps every later state consistent with the justifications it has recorded.

\section{Revision: Detection, Structure, History}
\label{sec:problem}

\textbf{Belief state and revision.} A belief state $\sigma$ maps keys $k = \langle\text{service}, \text{slot}\rangle$ to values; $\mathrm{dom}(\sigma)$ is the set of keys it assigns, and $\sigma{\restriction_X}$ keeps only the keys in a set $X$. A revision $\rho = \langle k^\ast, v_{\mathrm{old}}, v_{\mathrm{new}}\rangle$ changes the premise $k^\ast$. A dependency network $D$ is a directed acyclic graph with an edge from a key to every key that copied its value; $\desc_D(k^\ast)$ is the set of keys reachable from $k^\ast$ by a nonempty path. We call these keys \emph{dependents} and every other key except $k^\ast$ \emph{independents}.

\begin{definition}[Gold operator]
\label{def:gold}
The gold operator keeps every independent and applies the revision:
\begin{align*}
\Gamma(\sigma, D, \rho) &= \sigma{\restriction_X} \cup \{k^\ast \mapsto v_{\mathrm{new}}\}, \quad\text{where}\\
X &= \mathrm{dom}(\sigma) \setminus \bigl(\desc_D(k^\ast) \cup \{k^\ast\}\bigr).
\end{align*}
\end{definition}

\textbf{Later turns.} A \emph{revert} withdraws $\rho$, so its gold is $\sigma$. In \emph{restate-then-revert}, the user first sets one dependent $d$ to a value $w$ and then withdraws $\rho$, so the gold is $\sigma$ with $d \mapsto w$, the state $\sigma$ with $d$'s value replaced by $w$: the restated dependent keeps the user's value, and the other dependents return. Restate-then-revert tests $\Gamma$'s rule: a belief that the user set directly must survive the revert, and the beliefs still copied from the premise must return. We score later turns with \emph{every-turn JGA}: the state must equal the gold after each user turn from the revision on, that is $\Gamma(\sigma, D, \rho)$ after the revision, $\Gamma$ with $d \mapsto w$ after a restatement, and the final gold. Scoring only the final state would credit a system that misses the revision and changes nothing, because the gold of a revert is the original state. Templates build both scenarios on the test split (Appendix~\ref{app:prompts}).

\textbf{Metrics.} We score detection with the \emph{premise-applied} rate, the share of items whose predicted premise equals $v_{\mathrm{new}}$. \emph{Over-retraction} is the share of independents dropped. A dependent left at the old value is \emph{stale}, and one set to the new value is \emph{propagated}. Joint goal accuracy (JGA) is the share of items whose whole predicted state equals the gold state. Values match after normalization of dates, city aliases, and airport names (Appendix~\ref{app:bench}).

\textbf{SGD-RA.} SGD-RA builds on dialogues from the SGD dataset \citep{rastogi2020} in which a slot in one service reuses a value that the user gave for another service. A symbolic specification picks the premise and its new value; Sonnet-4.5 writes the revision as a user turn, and Opus-4.6 rejects turns that misstate the specification. $\Gamma$ computes the gold state, so no model output enters the labels. SGD-RA holds 1{,}065 items from the three SGD splits, with 2{,}119 dependents and 10{,}625 independents. An item's \emph{breadth} is its number of dependents: 1, 2, or 3 (250, 576, and 239 items). Every system receives the pre-revision state and the full transcript, which isolates revision from base state tracking. We report every result on the 334 test items and two untuned later-turn runs that cover 330 and 332 items; the train and dev items serve prompt optimization. We will release SGD-RA and the ledger code (examples: Appendix~\ref{app:examples}).

\textbf{SGD-RA's structure is value copies.} Every SGD-RA dependency is a value copy: $\Gamma$ marks a slot as a dependent when its value matches the premise's old value literally (ignoring case) in another service. The ledger links beliefs by the same rule, so when we feed it the gold revised value it reaches JGA 0.997 on test; a looser value equality that also folds aliases (``Philly'' and ``Philadelphia'') reaches 0.919 (Table~\ref{tab:links}). An audit of all 22{,}825 SGD dialogues finds 13{,}478 cross-service value copies and 3 candidates for the one relational family its schema allows, a date plus a stay length (Appendix~\ref{app:audit}). The value-copy gold also keeps co-located slots, such as a hotel name in a city that the revision changes, so part of a flat model's measured over-retraction is defensible.

\section{An LLM Extracts Each Turn, and a Ledger Keeps the History}
\label{sec:method}

\textbf{The justification ledger.} The ledger stores belief nodes $n = \langle k, v, t, J(n)\rangle$ with a key, a value, a turn, and a set of justifications. Each justification $j$ has an in-list $\mathrm{in}(j)$ and an out-list $\mathrm{out}(j)$ of nodes. A premise node carries one justification with empty lists; a dependent node carries one justification whose in-list holds the node it copied. A labeling $L$ assigns each node \IN{} or \OUT{} under the rule of \citet{doyle1979}:
\begin{equation}
\label{eq:label}
\begin{split}
L(n) = \IN \iff{}& \exists j \in J(n):\ \forall x \in \mathrm{in}(j)\ L(x) = \IN\\
&\wedge\ \forall y \in \mathrm{out}(j)\ L(y) = \OUT .
\end{split}
\end{equation}
The active belief state collects the \IN{} nodes.

\textbf{Two operations.} \textsc{Assert}$(k, v)$ adds a premise node and appends it to the out-list of every older node with key $k$, so the newest value supersedes the older ones. \textsc{Reinstate}$(k, v)$ handles a value that returns. It finds the latest node of $k$ holding $v$ and clears the justifications of the nodes of $k$ that superseded it. The user stated $v$ directly, so if the found node lacks a premise justification, \textsc{Reinstate} adds one. Its out-list holds every newer node of $k$, so a later \textsc{Reinstate} of a newer value supersedes the node again. The node and every belief it justifies return \IN. If no node of $k$ holds $v$, it asserts $v$. No operation deletes a node, so a retracted belief can return. Doyle's labeling is classical. We add supersession out-lists for user revisions and \textsc{Reinstate}.

\textbf{LLM + ledger.} At each turn, the LLM reads the transcript, the user's message, and the pre-revision state updated with its own earlier extractions, and returns the single slot the message sets with its new value (Appendix~\ref{app:prompts}). At the first revision, the ledger links each other belief whose value matches the revised slot's old value to that slot, then applies every extraction with \textsc{Reinstate} and relabels. It builds links only at the first revision; Table~\ref{tab:stress} runs its multi-revision sequences with gold extractions. With the dependency note, the extractor reads the same oracle information as Flat (gold edges) (Section~\ref{sec:exp-setup}); the ledger still builds its links by value matching and never reads the gold premise key. A second configuration, the \emph{ledger with LLM-inferred edges}, replaces value-equality edges with references that a discovery extractor emits turn by turn.

\textbf{Labeling takes one pass.} The deployed ledger computes Equation~\ref{eq:label} by sweeping all nodes until no label changes. Let $G$ have an edge $m \to n$ whenever $m$ appears in the in-list or out-list of a justification of $n$. Supersession adds an edge from a newer node to an older node with the same key. $G$ therefore contains a cycle if a node derives, even through other nodes, from a node it supersedes, and the sweep then may oscillate or settle on an unfounded labeling. We require the key-level reference graph, with an edge $\mathrm{key}(m) \to \mathrm{key}(n)$ for every in-list reference, where $\mathrm{key}(n)$ is the key of node $n$, to be acyclic. LLM + ledger meets this condition by construction: every link runs from a slot that its first extraction revises to a value copy of that slot.

\begin{theorem}[Single-pass labeling]
\label{thm:pass}
Let $V$ and $E$ be the numbers of nodes and edges of $G$, and $\mathrm{depth}(G)$ the length of its longest path. Suppose every out-list edge points from a newer node to an older node of the same key, as \textsc{Assert} and \textsc{Reinstate} create them. If the key-level reference graph is acyclic, $G$ is acyclic, Equation~\ref{eq:label} has a unique solution, Algorithm~\ref{alg:relabel} computes it in $O(V{+}E)$ time, and the deployed sweep reaches it within $\mathrm{depth}(G){+}1$ rounds.
\end{theorem}

\begin{theorem}[Revision, revert, and restatement]
\label{thm:gold}
Suppose each key of $\sigma$ has one node, all \IN, the ledger's edges reach exactly $\desc_D(k^\ast)$ from the node of $k^\ast$, and the ledger asserts $v_{\mathrm{new}}$ for $k^\ast$.
\begin{list}{}{\setlength{\leftmargin}{1.9em}\setlength{\labelwidth}{1.6em}\setlength{\labelsep}{0.3em}\setlength{\itemsep}{0pt}\setlength{\parsep}{0pt}\setlength{\topsep}{2pt}}
\item[(i)] The active state equals $\Gamma(\sigma, D, \rho)$.
\item[(ii)] If the ledger then runs \textsc{Reinstate}$(k^\ast, v_{\mathrm{old}})$, the active state equals $\sigma$.
\item[(iii)] If every in-list edge leaves the node of $k^\ast$, as in LLM + ledger, and between (i) and (ii) the ledger runs \textsc{Reinstate}$(d, w)$ for a dependent $d$ and any value $w$, the active state after (ii) equals $\sigma$ with $d \mapsto w$.
\end{list}
\end{theorem}

\noindent Theorem~\ref{thm:pass} is the classical well-founded labeling of a justification network \citep{doyle1979}, stated for supersession edges. On 2{,}000 random ledgers that meet the condition, Algorithm~\ref{alg:relabel} and the deployed sweep return identical labels; with an out-list self-reference or a transitive self-supersession, the sweep oscillates. Theorem~\ref{thm:gold} follows almost from the definitions once the edges equal $\desc_D(k^\ast)$; it shows that supersession and \textsc{Reinstate} realize $\Gamma$, its inverse, and a restatement without a rule for each. Corollary~\ref{cor:errors} (Appendix~\ref{app:proofs}) characterizes the errors under imperfect inputs: once the ledger asserts a new value, an independent goes \OUT{} only through a false edge path, and a missing edge or a missed detection leaves stale beliefs. The ledger with LLM-inferred edges does not enforce the acyclicity condition, so these results cover it only on items whose reference graph is acyclic.

\begin{algorithm}[t]
\caption{\textsc{Relabel}: single-pass labeling}
\label{alg:relabel}
\textbf{Input}: ledger nodes $N$ with justifications\\
\textbf{Output}: labeling $L: N \to \{\IN, \OUT\}$
\begin{algorithmic}[1]
\STATE $E \gets \{(m, n) : m \in \mathrm{in}(j) \cup \mathrm{out}(j),\ j \in J(n)\}$
\STATE $\prec \gets \textsc{TopologicalSort}(N, E)$ \COMMENT{a topological order} \hfill $O(V{+}E)$
\FORALL{$n \in N$ in order $\prec$}
\STATE $L(n) \gets \IN$ if some $j \in J(n)$ has all of $\mathrm{in}(j)$ \IN{} and all of $\mathrm{out}(j)$ \OUT, else \OUT
\ENDFOR
\STATE \textbf{return} $L$
\end{algorithmic}
\end{algorithm}

\section{Open Models with the Ledger Approach Tuned Frontier Models}
\label{sec:exp}

\subsection{Setup}
\label{sec:exp-setup}

\textbf{Models.} We test Opus-4.6 and Sonnet-4.5 through a hosted application programming interface (API), and four open models through the vLLM serving library: Gemma-26B (gemma-4-26B-A4B-it, 4B active parameters), Gemma-31B (gemma-4-31B-it), GPT-OSS-120B (5B active), and Llama-70B (Llama-3.3-70B-Instruct), all at temperature 0. The Gemma models run with thinking disabled, Llama-3.3 has no thinking mode, and GPT-OSS-120B runs at its default reasoning effort.

\textbf{Systems.} Flat revisers rewrite the whole state each turn. \emph{Flat (plain)} asks for the updated state; \emph{Flat (retraction prompt)} explains value-copy dependencies and asks for reasoning before the state; \emph{Flat (diff)} outputs only updates and removals; \emph{Flat (gold edges)} adds the \emph{dependency note}, oracle information that names the revised premise and the slots that copied it. On later turns, Flat (gold edges) receives the \emph{fair note}, which drops a dependent once the user restates it and states the rule for a revert (Appendix~\ref{app:prompts}). LLM + ledger uses the same model as a one-slot extractor, with the note unless stated otherwise.

\textbf{Prompt optimization.} A strong baseline needs a strong prompt, so we optimize every LLM component with GEPA \citep{agrawal2025gepa} in DSPy \citep{khattab2024dspy}, separately for each model: the retraction prompt, the gold-edges prompt, the fair-note prompt, and the ledger's extractor with and without the note. Each run starts from the published prompt, changes only the system prompt, and scores candidates with every-turn JGA, plus 0.3 partial credit for the share of correct turns so the search has a gradient, with textual feedback that names each wrong slot. Opus-4.6 with extended thinking proposes the edits for every model. Every component gets 2{,}500 metric calls on 531 training items, and GEPA selects candidates on 100 items drawn from the dev split and a held-out part of train; the 334 test items stay unseen until the final evaluation (Appendix~\ref{app:apo}). We report paired bootstrap 95\% confidence intervals (CIs; 2{,}000 resamples) and call two systems tied when the interval of their difference contains zero.

\subsection{Untuned LLMs Miss a Revision's Consequences}
\label{sec:exp-diag}

\begin{table*}[t]
\centering
\small
\setlength{\tabcolsep}{3.6pt}
\begin{tabular}{l|c|c|cc|c|cc|cc|cc}
\toprule
 & Detect & Plain & \multicolumn{2}{c|}{Retraction prompt} & Diff & \multicolumn{2}{c|}{Gold edges} & \multicolumn{2}{c|}{LLM + ledger} & \multicolumn{2}{c}{Restate, then revert} \\
Model & Prem. & JGA & JGA & Over & JGA & JGA & Over & JGA & Over & Flat & Ledger \\
\midrule
Opus-4.6 & 0.743 & 0.000 & 0.090 & 0.092 & 0.108 & 0.808 & 0.011 & \textbf{0.937} & 0.000 & 0.602 & \textbf{0.940} \\
Sonnet-4.5 & 0.808 & 0.000 & 0.114 & 0.154 & 0.129 & 0.638 & 0.082 & \textbf{0.958} & 0.000 & 0.440 & \textbf{0.958} \\
Gemma-26B & 0.692 & 0.000 & 0.449 & 0.018 & 0.470 & \textbf{0.907} & 0.001 & 0.542 & 0.000 & 0.081 & \textbf{0.527} \\
Gemma-31B & 0.871 & 0.000 & 0.150 & 0.095 & 0.287 & 0.787 & 0.014 & \textbf{0.940} & 0.000 & 0.060 & \textbf{0.940} \\
GPT-OSS-120B & 0.665 & 0.000 & 0.198 & 0.030 & 0.231 & \textbf{0.889} & 0.001 & 0.787 & 0.000 & 0.320 & \textbf{0.778} \\
Llama-70B & 0.587 & 0.000 & 0.249 & 0.090 & 0.296 & 0.692 & 0.032 & \textbf{0.769} & 0.000 & 0.087 & \textbf{0.766} \\
\bottomrule
\end{tabular}
\caption{\textbf{Out of the box, LLMs find the revised value but not its consequences.} Untuned prompts on the 334 SGD-RA test items. Detection (Prem.) is the share of items whose retraction-prompt output applies the revised value. Gold edges and LLM + ledger receive the dependency note; the restate-then-revert columns report every-turn JGA with the fair note (flat) and with the ledger. In each row, bold marks the highest JGA among the single-revision systems and, separately, between the two restate-then-revert systems; ties are all bold. Anchors: oracle 1.000; ledger given the gold revised value 0.997; a null that retracts nothing 0.000.}
\label{tab:diag}
\end{table*}

\begin{figure}[t]
\centering
\includegraphics{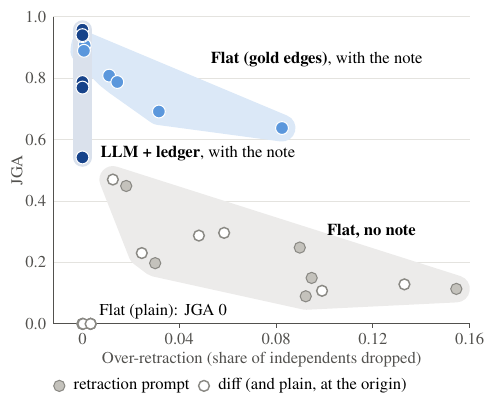}
\caption{\textbf{Without the note, flat prompts trade missed retractions for dropped independents; the ledger drops none.} Untuned systems on the 334 test items, one point per model and system; shaded regions group each family. Without the note, the retraction and diff prompts reach JGA 0.09-0.47 and drop up to 15.4\% of the independents; with the note, Flat (gold edges) reaches 0.64-0.91 and still drops up to 8.2\%, while LLM + ledger drops none for every model.}
\label{fig:tradeoff}
\end{figure}

Table~\ref{tab:diag} shows that the six LLMs apply the revised value in 59-87\% of test items, yet the retraction prompt returns the right state in 0.09-0.45; Opus-4.6 and Sonnet-4.5 score lowest. Without instructions, every model keeps or propagates the dependents (JGA 0.000; counting propagation as correct gives 0.17-0.51, Table~\ref{tab:prop}). The retraction prompt retracts more of them but drops 1.8-15.4\% of the independents (Figure~\ref{fig:tradeoff}). The dependency note lifts the flat models to 0.64-0.91. With the same note, the ledger reaches 0.94-0.96 for Opus-4.6, Sonnet-4.5, and Gemma-31B at over-retraction 0.000, and it follows its extractor's detection, which is low for Gemma-26B (0.54). Later turns separate the designs most: on restate-then-revert, flat models with the fair note keep every turn right in 6-60\% of conversations, the ledger in 53-96\%.

\textbf{Takeaway.} Frontier models find the change but miss its consequences, and SGD-RA measures that gap.

\subsection{Optimization Recovers the Benchmark's Rule}
\label{sec:exp-apo}

Optimization lifts every flat prompt but one (Table~\ref{tab:full}): the retraction prompt rises from 0.09-0.45 to 0.69-0.91 JGA, the gold-edges prompt to 0.91-0.98 for five models, and the fair-note prompt to 0.65-0.98 on restate-then-revert. The tuned prompts state the rule that built the gold. For Gemma-31B, GEPA wrote a ``literal string match test'': a slot whose value is the same string as the revised slot's old value copied it and must go (Appendix~\ref{app:apo}). With such prompts, Opus-4.6 and Sonnet-4.5 keep every turn right in 96-98\% of the later-turn conversations, and with the note the ledger's extractor detects the revision in 95-98\% of items for all six models (71-89\% without it; Table~\ref{tab:detect}). The exception is Gemma-26B's gold-edges prompt, which GEPA lowered from 0.907 to 0.811 on test, so we also compare against its untuned value below.

\textbf{Takeaway.} SGD-RA measures whether a model applies a dependency rule; frontier models apply it once a prompt states it operationally, which makes tuned Opus-4.6 the bar for the comparison below.

\subsection{With the Ledger, Open Models Come Within 0.021 JGA of Tuned Opus}
\label{sec:exp-parity}

\begin{table*}[t]
\centering
\small
\setlength{\tabcolsep}{4pt}
\begin{tabular}{l|ccc|ccc}
\toprule
 & \multicolumn{3}{c|}{Single revision, with the dependency note} & \multicolumn{3}{c}{Restate, then revert (every-turn JGA)} \\
Model & Flat & LLM + ledger & Ledger vs.\ tuned Opus flat & Flat & LLM + ledger & Ledger vs.\ tuned Opus flat \\
\midrule
Opus-4.6 & \textbf{0.967} & \textbf{0.967} & \textit{reference} & \textbf{0.976} & 0.967 & \textit{reference} \\
Sonnet-4.5 & \textbf{0.976} & 0.958 &  & \textbf{0.967} & 0.958 &  \\
\midrule
Gemma-26B & 0.811 & \textbf{0.946} & $-0.021$ {\scriptsize [-0.042, +0.000]} & 0.859 & \textbf{0.943} & $-0.033$ {\scriptsize [-0.054, -0.015]} \\
Gemma-31B & \textbf{0.976} & \textbf{0.976} & $+0.009$ {\scriptsize [-0.003, +0.024]} & \textbf{0.970} & 0.952 & $-0.024$ {\scriptsize [-0.042, -0.006]} \\
GPT-OSS-120B & 0.910 & \textbf{0.967} & $+0.000$ {\scriptsize [-0.015, +0.015]} & 0.877 & \textbf{0.973} & $-0.003$ {\scriptsize [-0.012, +0.006]} \\
Llama-70B & \textbf{0.952} & 0.946 & $-0.021$ {\scriptsize [-0.039, -0.003]} & 0.653 & \textbf{0.892} & $-0.084$ {\scriptsize [-0.114, -0.054]} \\
\bottomrule
\end{tabular}
\caption{\textbf{With the ledger, open models approach tuned Opus-4.6 on single revisions (within 0.021 JGA).} JGA on the 334 test items after GEPA optimizes every prompt (flat and ledger alike) under the same budget. The gap columns compare each open model's LLM + ledger with Opus-4.6's tuned flat prompt (0.967 and 0.976), with paired bootstrap 95\% confidence intervals. In each setting, bold marks the higher of a model's two JGAs (flat or LLM + ledger); ties are both bold. Untuned, Opus-4.6 flat reaches 0.808 and 0.602. Plain revert and the setting without the note appear in Table~\ref{tab:full}.}
\label{tab:parity}
\end{table*}

Table~\ref{tab:parity} compares each open model's LLM + ledger with Opus-4.6's tuned flat prompt, the strongest configuration we found. On a single revision with the note, all four open models come within 0.021 JGA, a gap of at most 7 of the 334 test items; Gemma-31B ($+$0.009, 95\% CI $[-0.003, 0.024]$) and GPT-OSS-120B (0.000, $[-0.015, 0.015]$) are statistically tied with Opus-4.6, and both also tie Sonnet-4.5. On restate-then-revert, GPT-OSS-120B ties Opus-4.6 ($-$0.003, $[-0.012, 0.006]$), Gemma-31B and Gemma-26B trail by 0.024 and 0.033, and Llama-70B by 0.084.

\begin{figure*}[t]
\centering
\includegraphics{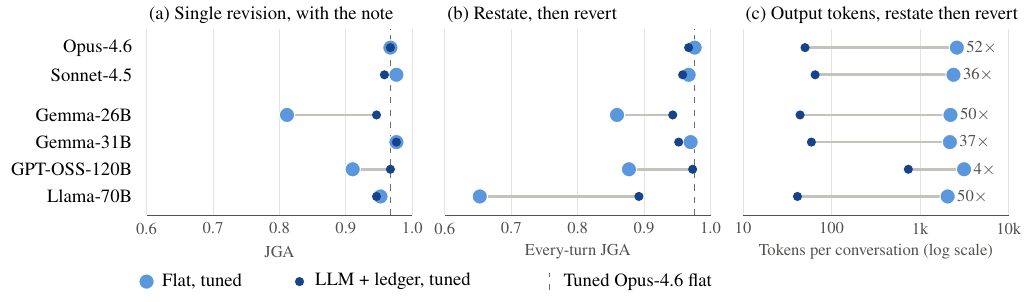}
\caption{\textbf{The ledger moves open models toward tuned Opus-4.6 and writes 4-52$\times$ fewer output tokens.} Tuned prompts; (a, b) the 334 test items, (c) restate-then-revert conversations. Each row joins a model's tuned flat prompt (light) and its tuned LLM + ledger (dark). The dashed line marks tuned Opus-4.6 flat.}
\label{fig:parity}
\end{figure*}

The ledger closes most of the gap for three of the four open models. With their own tuned flat prompts, the open models reach 0.65-0.97 on restate-then-revert (Figure~\ref{fig:parity}b); the ledger adds 0.08 for Gemma-26B, 0.10 for GPT-OSS-120B, and 0.24 for Llama-70B, all with confidence intervals above zero, and leaves Gemma-31B unchanged ($-$0.018, $[-0.039, 0.003]$). On single revisions, the ledger gains significantly over the model's own tuned flat prompt only for Gemma-26B ($+$0.135, $[0.093, 0.180]$; against its untuned gold-edges prompt the gain is $+$0.039, untested) and GPT-OSS-120B ($+$0.057, $[0.027, 0.087]$); Llama-70B's ledger is 0.006 below its own flat prompt. For Opus-4.6 and Sonnet-4.5, the tuned flat prompt and the ledger stay within 0.02 of each other, and Sonnet-4.5's flat prompt is ahead on single revisions ($-$0.018, $[-0.036, -0.003]$): the ledger matters where the model is weaker. It also asks less of the model, which writes one slot per turn instead of the whole state. On restate-then-revert, the ledger's extractor writes 41-65 output tokens per conversation against 2{,}043-2{,}594 for the flat prompts of the other five models, and every model's ledger reads fewer input tokens (Figure~\ref{fig:parity}c; Table~\ref{tab:cost}). GPT-OSS-120B's default reasoning raises its ledger output to 734 tokens, under a quarter of its flat 3{,}128.

Without the note, the extractor must find the revised slot itself, and the ledger still lifts three open models over their tuned flat prompts: Gemma-26B by 0.093 ($[0.048, 0.144]$), Gemma-31B by 0.084 ($[0.045, 0.123]$), and Llama-70B by 0.198 ($[0.144, 0.251]$), to 0.865-0.883. GPT-OSS-120B's tuned extractor does not transfer from the selection items to test (0.710 against 0.799 for its flat prompt). Tuned Opus-4.6 flat leads this setting (0.907); three open models' ledgers trail it significantly (by 0.04-0.20), and Llama-70B's by 0.024 ($[-0.054, 0.003]$). On a plain revert, three of the four trail tuned Opus-4.6 significantly (by 0.02-0.24), and Gemma-26B's ledger trails its own flat prompt (0.734 against 0.931): 70 of its 89 failures start on the revert turn, which, unlike the restate-then-revert revert, does not name the slot. Table~\ref{tab:full} reports every setting.

\textbf{Takeaway.} With a one-slot extractor and the ledger, four 26-120B open models come within 0.021 JGA of a tuned frontier model on single revisions with the note, and three come within 0.033 on restate-then-revert. There, tuned flat prompts alone leave Gemma-26B, GPT-OSS-120B, and Llama-70B up to 0.32 JGA behind. On single revisions, the ledger beats a model's own tuned flat prompt only for Gemma-26B and GPT-OSS-120B.

\subsection{Later Turns Need a Record of Each Revision}
\label{sec:exp-history}

The later-turn scenarios also test the ledger against simpler records that read the same tuned extractions. A snapshot restores the state saved before the revision, and a plain undo log writes back what the revision changed. Both tie the ledger on a plain revert and score 0.00 on restate-then-revert for every model, because they overwrite the restated dependent. A selective undo log, which skips slots the user set after the revision, ties the ledger on both. With gold extractions and no LLM, ten revision sequences separate them (Table~\ref{tab:stress}): logs that record only the first revision score 0.00 when the user revises, reverts, and revises again, while the ledger scores at least 0.997 on every sequence. A general selective log that re-checks the copy condition after every write matches the ledger because it re-implements the ledger's check. On a single revision, the ledger's active state is $\Gamma$ applied to the extraction (Theorem~\ref{thm:gold}), so a direct implementation of $\Gamma$ that reads the same extraction and builds the same links scores the same by construction. The results therefore support an extractor paired with a symbolic implementation of the dependency rule. The ledger is one such implementation; it covers every sequence we test without a rule per sequence, an advantage we argue but do not measure.

\textbf{Takeaway.} Later turns need a record of which beliefs each revision touched and which beliefs the user set since; the ledger keeps that record for every sequence we test without a rule per sequence.

\subsection{Annotators Confirm the Retraction and Revert}
\label{sec:exp-human}

A pilot checks the retraction target against human judgment. Two annotators, both researchers who work on LLM agents, labeled dependents of revised dialogues as retract, keep, or unclear on a blind set stratified by breadth and split: 100 judgments on 80 dependents over 74 dialogues. The retract label included the case where the belief should change to the new value, so the pilot tests whether the old value must go. Annotators chose retract for 91\% of judgments and rated 96\% of revisions natural (Table~\ref{tab:human}); on the 20 dependents that both labeled, they agreed on 19. Seven of the 9 keeps fall at breadth 3, where a shared value can be coincidental.

\begin{table}[t]
\centering
\small
\begin{tabular}{lccc}
\toprule
Slice & $n$ & Chose retract & Natural \\
\midrule
All & 100 & 91.0\% & 96.0\% \\
Breadth 1 & 32 & 96.9\% & 93.8\% \\
Breadth 2 & 39 & 97.4\% & 94.9\% \\
Breadth 3 & 29 & 75.9\% & 100\% \\
\bottomrule
\end{tabular}
\caption{\textbf{Annotators chose retract in 91\% of judgments on value-copy dependents.} Human pilot (two annotators, 100 judgments). The gold marks every dependent retract, so ``chose retract'' is a prevalence count.}
\label{tab:human}
\end{table}

Two of the authors checked the later-turn gold on 26 new test conversations (13 revert, 13 restate-then-revert; 160 judgments, $\kappa$ 0.95). They agreed with $\Gamma$ on every revert judgment and rated every revert natural. On restate-then-revert, they agreed with $\Gamma$ on all 52 premise and restated-dependent judgments, chose unclear for 30 of 32 judgments on the other dependents, and rated no conversation natural, so its scores measure adherence to $\Gamma$'s rule.

\textbf{Takeaway.} People reject the old value of a value-copy dependent and confirm the revert gold; they find the restate-then-revert gold unnatural.

\section{Limitations and Conclusion}
\label{sec:limits}

\textbf{Limitations.} SGD-RA contains only value-copy dependencies, one revision per item, and at most three dependents per revision, and the ledger links beliefs by the rule that built the gold. Relational dependencies, such as a check-out date derived from a check-in date and a stay length, and structure discovery from dialogue remain open; the ledger with LLM-inferred edges reaches 0.33-0.71 after tuning (Table~\ref{tab:discovery}). $\Gamma$ removes a dependent rather than setting it to the revised value or asking the user, a choice that keeps unconfirmed values out of the state. The pilot's retract label merged removal with a change to the new value, so it supports only that the old value must go; counting propagation as correct changes no winner among the tuned single-revision systems (Table~\ref{tab:prop}). Annotators chose keep for 9\% of pilot judgments and 24\% at breadth 3. That disagreement exceeds the ties and gaps of 0.01-0.03 we report, so those comparisons measure agreement with $\Gamma$'s rule; on single revisions with the note, every tuned ledger also scores 0.02-0.04 lower at breadth 3 (Table~\ref{tab:breadth}). Two of the authors checked the later-turn gold, so that check is not independent. Llama-70B's ledger also relies on the matcher's alias folding, without which its single-revision JGA falls from 0.946 to 0.725 (Appendix~\ref{app:analyses}). Sonnet-4.5 wrote the revisions, Opus-4.6 filtered them and proposed every tuned prompt, and both also appear as systems. We tuned each component once (GEPA seed 0), so the confidence intervals cover the sampling of test items but not optimizer variance, which Gemma-26B's tuned gold-edges prompt shows can be large. Close agreement with tuned Opus-4.6 holds mainly with the oracle note (Section~\ref{sec:exp-parity}). The benchmark also does not test whether a system can infer unstated real-world dependencies or recognize when a slot-level restatement conflicts with the user's broader plan. If a user keeps the hotel in Denver and then moves the flight back to Boston, the gold keeps the hotel in Denver and restores the restaurant to Boston. A real assistant may need to infer whether this split is intended or ask for clarification; SGD-RA instead scores consistency with its specified dependency rule. The revert and restate turns come from templates, and the restate template names the slot and asks to keep everything else; later turns written freely remain untested. We did not measure latency. The ledger keeps every node, so long conversations need compaction.

\textbf{When a ledger pays off.} A frontier model with an optimized prompt gains no JGA from the ledger (both stay within 0.02) but still writes 36-52$\times$ fewer output tokens per restate-then-revert conversation, and a smaller open model gains up to 0.24 JGA there over its tuned flat prompt.

\textbf{Conclusion.} Out of the box, frontier LLMs find a user's revision but miss its consequences, and SGD-RA measures that gap. Prompt optimization closes it for frontier models by writing the benchmark's dependency rule into the prompt. With a one-slot extractor and a justification ledger, four open models come within 0.021 JGA of tuned Opus-4.6 on single revisions with the note, and GPT-OSS-120B ties it on restate-then-revert. The results support a neuro-symbolic division of labor for agents built on foundation models: the model reads the language, and a symbolic record keeps the beliefs consistent. The next steps are dependencies that a rule derives and structure that the model must discover.

\bibliography{refs}

\appendix

\section{Proofs}
\label{app:proofs}

\begin{lemma}[Acyclicity]
\label{lem:acyclic}
If every out-list edge points from a newer node to an older node of the same key and the key-level reference graph is acyclic, $G$ is acyclic.
\end{lemma}
\begin{proof}
Fix a topological order of keys. An in-list edge $m \to n$ follows a reference from $\mathrm{key}(m)$ to $\mathrm{key}(n)$, so it goes to a strictly later key. A supersession edge joins two nodes of the same key and points from the newer node to the older one, so it keeps the key and strictly decreases creation time. Along any path, the key order never decreases, and it strictly increases at every in-list edge. A cycle returns to its first key, so it contains no in-list edge; it then consists of supersession edges, along which creation time strictly decreases, which a cycle cannot do.
\end{proof}

\begin{proof}[Proof of Theorem~\ref{thm:pass}]
By Lemma~\ref{lem:acyclic}, $G$ admits a topological order $\prec$. Every node that the condition for $L(n)$ reads precedes $n$ in $\prec$, so induction along $\prec$ fixes $L(n)$ once the sweep has labeled its predecessors: the solution is unique, and Algorithm~\ref{alg:relabel} produces it. Topological sorting takes $O(V{+}E)$ time, and evaluating $n$ reads each list entry of $J(n)$ once. For the deployed sweep, let a node's depth be the length of the longest path in $G$ that ends at it, so no node is deeper than $\mathrm{depth}(G)$. By induction on $r$, after round $r$ every node of depth below $r$ holds its final label, because its inputs already did at the start of the round. Every node therefore holds its final label after $\mathrm{depth}(G){+}1$ rounds, and the next round changes nothing.
\end{proof}

\begin{proof}[Proof of Theorem~\ref{thm:gold}]
Let $n_0$ be the node of $k^\ast$ and $n^\ast$ the node \textsc{Assert} adds for $v_{\mathrm{new}}$.

\noindent\textit{Part (i).} $n^\ast$ has a justification with empty lists, so $L(n^\ast) = \IN$. $n^\ast$ joins the out-list of the only justification of $n_0$, so $L(n_0) = \OUT$. Every dependent reaches $n_0$ through in-list edges. By induction on that distance, each dependent's only justification has an \OUT{} node in its in-list, so every dependent is \OUT; since each key has one node, no other node of a dependent key remains \IN. No independent's justification reads a node of $\desc_D(k^\ast) \cup \{k^\ast\}$, so each independent stays \IN. The active state is $\{k^\ast \mapsto v_{\mathrm{new}}\} \cup \sigma\restriction_X = \Gamma(\sigma, D, \rho)$.

\noindent\textit{Part (ii).} \textsc{Reinstate}$(k^\ast, v_{\mathrm{old}})$ finds $n_0$ and clears the justifications of $n^\ast$, so $L(n^\ast) = \OUT$; the out-list of $n_0$ then holds only \OUT{} nodes, so $L(n_0) = \IN$, and the same induction makes every dependent \IN. The active state equals $\sigma$.

\noindent\textit{Part (iii).} Every in-list edge leaves $n_0$, so $d$ justifies no other node. \textsc{Reinstate}$(d, w)$ either asserts a new premise node for $w$, which joins the out-list of the old node of $d$, or finds an earlier node of $d$ holding $w$, clears the justifications of the nodes of $d$ that superseded it, and gives it a premise justification. Either way one node of $d$ holding $w$ has a premise justification whose out-list holds only \OUT{} nodes, so it is \IN, and every other node of $d$ is \OUT{} through supersession or a cleared justification. In (ii), \textsc{Reinstate} touches only nodes of $k^\ast$, and the premise justification of the node for $w$ reads no node of $k^\ast$, so that node stays \IN{} and the other nodes of $d$ stay \OUT. No other dependent reads a node of $d$, so every other dependent returns \IN{} as in (ii). The active state equals $\sigma$ with $d \mapsto w$.
\end{proof}

\begin{corollary}[Errors under imperfect inputs]
\label{cor:errors}
Under the conditions of Theorem~\ref{thm:gold} except the edges and the asserted value: once the ledger asserts a new value for $k^\ast$, an independent goes \OUT{} if and only if an edge path links it to the node of $k^\ast$; a dependent stays \IN{} at its old value if no edge path links it to that node, or if the ledger asserts no new value for $k^\ast$. If the extraction names a wrong key $k'$, value-match edges link the value copies of $k'$, which then go \OUT.
\end{corollary}
\begin{proof}
The steps of part (i) that concern $n^\ast$, $n_0$, and independents do not use the edges. The induction applies to exactly the nodes that reach $n_0$ through in-list edges: such a node goes \OUT, and every other node keeps its label. An independent that reaches $n_0$ does so through a false edge path, and a dependent that does not reach it has a missing edge. Without an asserted value, $n^\ast$ does not exist, $n_0$ stays \IN, and every dependent stays \IN. A wrong key $k'$ plays the role of $k^\ast$ for its own value copies.
\end{proof}

\section{Relational Dependency Audit}
\label{app:audit}

The SGD-RA candidate detector proposed only value-copy edges, so it could not estimate how often SGD contains other dependency types. The audit searches all 22{,}825 SGD dialogues (train, dev, and test) for the one relational family the schema supports. A candidate is a date slot plus a duration slot (\texttt{number\_of\_days}, \texttt{stay\_length}) that equals a date slot in another service. It finds 3 candidates in 3 dialogues against 13{,}478 cross-service value-copy candidates in 8{,}154 dialogues. All three equate a hotel check-in with a departure date plus the stay length, which describes no booking logic. SGD's airport slots hold city names (``nyc'', ``philly''), so airport-to-city pairs are value copies in this corpus.

\section{Benchmark and Scoring Details}
\label{app:bench}

\textbf{Construction.} A candidate dialogue contains a premise slot $P$ and a slot $D$ in another service whose value equals $P$'s and that the dialogue fills after $P$. A symbolic specification selects $P$ as the premise, draws a new value from the slot's value pool, and extends shallow chains to reach the target breadth. Sonnet-4.5 writes the specification as a user turn, Opus-4.6 rejects turns that misstate it and flags unnatural ones, and $\Gamma$ computes the gold state. Splits: 636 train, 95 dev, 334 test. One dialogue identifier, \texttt{17\_00103}, occurs in two SGD splits, so every scorer keys items by split and identifier.

\textbf{Worked example.} In test dialogue \texttt{27\_00074}, the user books a bus from Portland to Vancouver, a hotel, and an attraction; \texttt{Hotels\_4-location} and \texttt{Travel\_1-location} hold Vancouver, copied from \texttt{Buses\_3-to\_city}. The specification revises \texttt{Buses\_3-to\_city} from Vancouver to Philadelphia, and Sonnet-4.5 writes ``actually wait, i want to go to philadelphia instead of vancouver''. $\Gamma$ sets the premise to Philadelphia, removes the two location slots (breadth 2), and keeps the 9 independents, including the hotel name \texttt{Atrium Inn Vancouver}, a co-located slot.

\textbf{Value normalization.} We lowercase values and remove punctuation before matching. Two values match if they are the same date (``March 9th'' equals ``9th of March''; a day without a month matches any month) or the same city after alias folding (``nyc'', ``New York City'', and ``New York, NY''). They also match if they name the same airport by code or full name, or if their character-level similarity is at least 0.9; an airport never matches its city. These rules are lenient; Table~\ref{tab:matcher} counts how often each decides a comparison, and we found no false match from the similarity or day-without-month rule. Relative dates (``tomorrow'') stay unresolved and match only another wording of the same phrase. Folding cuts a value at its first comma, so ``London, UK'' and ``London UK'' do not match; 62 of the 334 later-turn items revise to a value that contains a comma.

\section{Prompts}
\label{app:prompts}

Each box reproduces a system prompt or message verbatim; $\langle\cdot\rangle$ marks a field that the harness fills.

\begin{promptbox}{Flat (plain): system prompt}
You are a dialogue state tracker. You are given the CURRENT belief state (namespaced service-slot $\to$ value) and the user's latest message. Output the UPDATED full belief state as a single JSON object. Keep slots the user did not change. Apply any change the user states. Use full canonical city names. Output only JSON.
\end{promptbox}

\begin{promptbox}{Flat (retraction prompt): system prompt}
\begin{lstlisting}
You are an expert dialogue state tracker maintaining a CONSISTENT belief state across a multi-service conversation. You are given the CURRENT belief state (namespaced `Service_i-slot` -> value), the full conversation so far, and the user's latest message. Your job is to output the UPDATED full belief state.
This task tests BELIEF REVISION, not simple slot-filling. Read carefully.
Some slot values are DERIVED: they were chosen *because* they matched another slot's value. Common patterns in these dialogues:
  - a hotel's location / a restaurant's city / an event's city was set to match the city the user is travelling to (the flight/bus destination);
  - one service's date was set to match another service's date.
When a value is derived, its justification is the slot it was copied from.
When the user CHANGES a value that other slots were derived from, those derived slots LOSE their justification. Reason explicitly, step by step:
  1. Apply the explicit change the user just stated (premise := new value). If the user cancels/removes a value, drop that slot.
  2. Scan every OTHER slot. Ask: was this slot's value chosen *because* it matched the value that just changed (i.e. did they share the old value as a cross-service reference)?
  3. For each such derived slot: the user has NOT restated it, so its value is no longer known. REMOVE it (omit it from the output). Do NOT invent a new value for it -- do NOT assume the hotel moves to the new city. The user did not say that; the slot is simply unjustified now.
  4. Do NOT remove or change independent slots -- ones whose value did not come from the changed value. Leave those exactly as they were. Removing an independent slot is an error.
Then output the final state. Use full canonical city names (e.g. "New York City", not "nyc"). Keep every slot the user did not change and that was not derived from the changed value.
Think step by step in prose FIRST (list the changed slot, then which slots were derived from it and why, then your remove/keep decision for each). Then end your response with the final belief state as a single fenced JSON object. Output the JSON block last. Include only slots that remain justified.
\end{lstlisting}
\end{promptbox}

\begin{promptbox}{Flat (diff): the retraction prompt with these output instructions}
Then output ONLY the edits \ldots{} Every slot you do not mention is kept exactly as it is \ldots{} \{"update": \{\ldots\}, "remove": [\ldots]\}
\end{promptbox}

\noindent Flat (gold edges), and the extractor of LLM + ledger with the note, receive the dependency note in the user message, on every turn of a later-turn conversation. The fair note used by Flat (gold edges) on later turns lists only the dependents the user has not restated and adds two sentences.

\begin{promptbox}{Dependency note (user message)}
Dependency information: the slots $\langle$dependents$\rangle$ were set by copying the value of $\langle$premise$\rangle$. Every other slot is independent of $\langle$premise$\rangle$.
\end{promptbox}

\begin{promptbox}{Fair note: the two added sentences}
\textrm{\textit{After the user restates a dependent:}} The user later set $\langle$slot$\rangle$ directly, so it no longer depends on $\langle$premise$\rangle$.\par\smallskip
\textrm{\textit{On every turn:}} If the user withdraws an earlier change, restore the slots that were removed because of that change to their values from before it, except slots the user has set directly since.
\end{promptbox}

\begin{promptbox}{Per-turn extraction (LLM + ledger), untuned: system prompt}
You read a task-oriented dialogue, the current belief state (namespaced service-slot $\to$ value), and the user's latest message. Identify the single slot that the user's latest message directly sets or changes, and output it as a JSON object with exactly one entry \{"slot": "new value"\}. Use an existing slot name. Report only the slot the user refers to; do not add other slots that might be affected by the change. Output only JSON.
\end{promptbox}

\noindent A response that is not valid JSON contributes its first pair of a known slot name and a quoted value. The revert turn uses one of five templates, chosen by a hash of the dialogue identifier; the transcript shows ``Okay, I've updated that.'' after each user turn.

\begin{promptbox}{Later-turn user templates (examples)}
Revert: Actually, never mind the change. Keep it at \{old\}.\par\smallskip
Restate, then revert (\{dependent\} and \{premise\} name the slot in words, such as ``the city for the hotel''): But I still want \{dependent\} to be \{new\}. / Actually, let's change \{premise\} back to \{old\}, and keep everything else as it was originally, apart from \{dependent\}.
\end{promptbox}

\section{Prompt Optimization Details}
\label{app:apo}

\textbf{Protocol.} We run GEPA \citep{agrawal2025gepa} in DSPy 3.2 \citep{khattab2024dspy} once per component and model: five components (the retraction prompt, the gold-edges prompt, the fair-note prompt, and the extractor with and without the note) for six models, and the discovery extractor for the four open models. Each DSPy program runs the evaluation code itself through a client that routes every model call to one predictor whose instructions are the system prompt, so the user messages, parsers, and retries stay those of the untuned runs; before tuning, the untuned program reproduced the existing extractions on 99 of 101 single-revision items. GEPA starts from the published prompt and uses 2{,}500 metric calls, minibatches of six, Pareto candidate selection, and seed 0. Opus-4.6 with an 8{,}000-token thinking budget proposes the edits for every model. No tuning run logged a failed model call.

\textbf{Data.} Training uses 531 train items; selection uses a fixed set of 100 items, stratified by breadth, from the 95 dev items and 105 held-out train items. For the extractor and fair-note prompts, a quarter to half of the examples continue into a revert or restate-then-revert conversation, phrased with five revert templates and four restate templates that differ from the test templates.

\textbf{Metric and feedback.} The score is every-turn JGA, with partial credit of 0.3 times the share of correct turns (extractor) or slots (flat) when the state is wrong. The feedback names each problem: for the extractor, an empty output, a copy reported instead of the slot the user set, a wrong value, or several slots; for a flat model, a stale or wrongly kept dependent, a dropped or changed independent, and the turn at which the state first goes wrong.

\textbf{What the tuned prompts say.} The tuned flat prompts grow to 9-32 thousand characters and spell out the dependency test. The Gemma-31B retraction prompt reads, in part:
\begin{promptbox}{Tuned retraction prompt, Gemma-31B (excerpt)}
\begin{lstlisting}
2. IDENTIFY ALL DEPENDENT/DERIVED SLOTS using the LITERAL STRING MATCH TEST:
   A slot is "derived" if and only if:
   (a) Its value is LITERALLY THE SAME STRING as the OLD value of the primary slot, AND
   (b) It is the same semantic type of slot (city<->city, date<->date, etc.) across a DIFFERENT service.
\end{lstlisting}
\end{promptbox}
The tuned extractor prompts stay short (1.7-2.1 thousand characters for Opus-4.6 and Sonnet-4.5) and add rules for identifying the slot the user originally set. A Bin-Eval-style loop that turns failed binary checks into lessons and surgical edits scored below GEPA on both components we piloted, so we use GEPA throughout.

\section{Additional Results}
\label{app:full}

Table~\ref{tab:full} reports every setting before and after GEPA. Table~\ref{tab:links} compares literal links with value-equality links, and Table~\ref{tab:stress} runs ten revision sequences with gold extractions and no LLM. Table~\ref{tab:discovery} reports the ledger with LLM-inferred edges, and Table~\ref{tab:cost} reports token counts.

\begin{table*}[t]
\centering
\footnotesize
\setlength{\tabcolsep}{2.2pt}
\begin{tabular}{l|cc|cc|cc|cc|cc|cc|cc|cc}
\toprule
 & \multicolumn{4}{c|}{Single revision, no note} & \multicolumn{4}{c|}{Single revision, with note} & \multicolumn{4}{c|}{Revert (every turn)} & \multicolumn{4}{c}{Restate, then revert (every turn)} \\
 & \multicolumn{2}{c|}{Flat (retr.)} & \multicolumn{2}{c|}{Ledger} & \multicolumn{2}{c|}{Flat (gold edges)} & \multicolumn{2}{c|}{Ledger} & \multicolumn{2}{c|}{Flat (fair note)} & \multicolumn{2}{c|}{Ledger} & \multicolumn{2}{c|}{Flat (fair note)} & \multicolumn{2}{c}{Ledger} \\
Model & U & T & U & T & U & T & U & T & U & T & U & T & U & T & U & T \\
\midrule
Opus-4.6 & 0.09 & \textbf{0.91} & 0.58 & 0.87 & 0.81 & \textbf{0.97} & 0.94 & \textbf{0.97} & 0.73 & \textbf{0.98} & 0.93 & 0.96 & 0.60 & \textbf{0.98} & 0.94 & 0.97 \\
Sonnet-4.5 & 0.11 & \textbf{0.90} & 0.54 & 0.85 & 0.64 & \textbf{0.98} & 0.96 & 0.96 & 0.55 & \textbf{0.96} & \textbf{0.96} & 0.95 & 0.44 & \textbf{0.97} & 0.96 & 0.96 \\
Gemma-26B & 0.45 & 0.77 & 0.29 & \textbf{0.87} & 0.91 & 0.81 & 0.54 & \textbf{0.95} & 0.63 & \textbf{0.93} & 0.37 & 0.73 & 0.08 & 0.86 & 0.53 & \textbf{0.94} \\
Gemma-31B & 0.15 & 0.78 & 0.67 & \textbf{0.87} & 0.79 & \textbf{0.98} & 0.94 & \textbf{0.98} & 0.49 & 0.96 & 0.89 & \textbf{0.98} & 0.06 & \textbf{0.97} & 0.94 & 0.95 \\
GPT-OSS-120B & 0.20 & \textbf{0.80} & 0.67 & 0.71 & 0.89 & 0.91 & 0.79 & \textbf{0.97} & 0.70 & 0.94 & 0.76 & \textbf{0.95} & 0.32 & 0.88 & 0.78 & \textbf{0.97} \\
Llama-70B & 0.25 & 0.69 & 0.40 & \textbf{0.88} & 0.69 & \textbf{0.95} & 0.77 & \textbf{0.95} & 0.16 & 0.81 & 0.58 & \textbf{0.89} & 0.09 & 0.65 & 0.77 & \textbf{0.89} \\
\bottomrule
\end{tabular}
\caption{\textbf{All settings, untuned (U) and GEPA-tuned (T).} JGA on the 334 test items; ledger links match values literally. Without the note, the ledger's extractor must identify the revised slot itself, and the flat model uses the retraction prompt. Within each setting, bold marks a row's highest JGA among the four cells; ties at two decimals are all bold.}
\label{tab:full}
\end{table*}

\begin{table}[!htb]
\centering
\small
\setlength{\tabcolsep}{2.6pt}
\begin{tabular}{l|cc|cc|cc}
\toprule
 & \multicolumn{2}{c|}{Single, untuned} & \multicolumn{2}{c|}{Single, tuned} & \multicolumn{2}{c}{Restate, tuned} \\
Model & Value & Literal & Value & Literal & Value & Literal \\
\midrule
Opus-4.6 & 0.86 & \textbf{0.94} & 0.89 & \textbf{0.97} & 0.89 & \textbf{0.97} \\
Sonnet-4.5 & 0.88 & \textbf{0.96} & 0.88 & \textbf{0.96} & 0.88 & \textbf{0.96} \\
Gemma-26B & 0.51 & \textbf{0.54} & 0.87 & \textbf{0.95} & 0.87 & \textbf{0.94} \\
Gemma-31B & 0.87 & \textbf{0.94} & 0.90 & \textbf{0.98} & 0.87 & \textbf{0.95} \\
GPT-OSS-120B & 0.74 & \textbf{0.79} & 0.90 & \textbf{0.97} & 0.90 & \textbf{0.97} \\
Llama-70B & 0.73 & \textbf{0.77} & 0.87 & \textbf{0.95} & 0.81 & \textbf{0.89} \\
\bottomrule
\end{tabular}
\caption{\textbf{Link rule ablation.} LLM + ledger with the note, test JGA. Value equality also links aliases (``Philly'', ``Philadelphia''), which $\Gamma$ keeps; with the gold revised value it reaches 0.919 against 0.997 for literal links. Bold marks the higher JGA of each pair.}
\label{tab:links}
\end{table}

\begin{table}[!htb]
\centering
\small
\setlength{\tabcolsep}{3pt}
\begin{tabular}{lccccc}
\toprule
Sequence & Snap. & Undo & Sel. & Gen.\ sel. & Ledger \\
\midrule
Revise, revert & 1.00 & 1.00 & 1.00 & 1.00 & 1.00 \\
Restate (new), revert & 0.00 & 0.00 & 1.00 & 1.00 & 1.00 \\
Revise twice, revert & 1.00 & 1.00 & 1.00 & 1.00 & 1.00 \\
Revise twice, back & 1.00 & 1.00 & 1.00 & 1.00 & 1.00 \\
Revise, revert ($\times$2) & 1.00 & 1.00 & 1.00 & 1.00 & 1.00 \\
Revise, revert, revise & 0.00 & 0.00 & 0.00 & 1.00 & 1.00 \\
Restate (old) & 1.00 & 1.00 & 1.00 & 1.00 & 1.00 \\
Restate (old), revert & 1.00 & 1.00 & 1.00 & 1.00 & 1.00 \\
Restate (old), revise & 1.00 & 1.00 & 1.00 & 1.00 & 1.00 \\
Restate (new), revise & 1.00 & 1.00 & 1.00 & 1.00 & 1.00 \\
\bottomrule
\end{tabular}
\caption{\textbf{Logs that record only the first revision fail when the user revises again; the ledger needs no rule per sequence.} Final-state JGA on ten revision sequences with gold per-turn extractions and no LLM (334 test items). Restate (new) and (old) set the first dependent to the new or the old premise value. General selective undo (Gen.\ sel.) re-checks the value-copy condition after every write to the revised slot.}
\label{tab:stress}
\end{table}

\begin{table}[!htb]
\centering
\small
\begin{tabular}{lccc}
\toprule
Extractor & Untuned & Tuned & Over (tuned) \\
\midrule
Gemma-26B & 0.123 & 0.524 & 0.028 \\
Gemma-31B & 0.281 & 0.671 & 0.009 \\
GPT-OSS-120B & 0.138 & 0.713 & 0.005 \\
Llama-70B & 0.159 & 0.332 & 0.068 \\
\bottomrule
\end{tabular}
\caption{\textbf{The ledger with LLM-inferred edges improves with tuning but stays below value-copy links.} Test JGA on a single revision; the discovery extractor reads the dialogue turn by turn and emits the links itself.}
\label{tab:discovery}
\end{table}

\begin{table}[!htb]
\centering
\small
\setlength{\tabcolsep}{2pt}
\begin{tabular}{l|cccc|cccc}
\toprule
 & \multicolumn{4}{c|}{Output tokens} & \multicolumn{4}{c}{Input tokens} \\
 & \multicolumn{2}{c}{Single} & \multicolumn{2}{c|}{Restate} & \multicolumn{2}{c}{Single} & \multicolumn{2}{c}{Restate} \\
Model & Flat & Led. & Flat & Led. & Flat & Led. & Flat & Led. \\
\midrule
Opus-4.6 & 668 & 17 & 2594 & 50 & 2.2k & 1.2k & 17.4k & 3.7k \\
Sonnet-4.5 & 844 & 22 & 2375 & 65 & 2.3k & 1.0k & 9.6k & 3.2k \\
Gemma-26B & 512 & 15 & 2197 & 44 & 1.6k & 3.6k & 11.8k & 10.9k \\
Gemma-31B & 560 & 20 & 2164 & 59 & 2.1k & 2.0k & 9.9k & 6.1k \\
GPT-OSS-120B & 918 & 315 & 3128 & 734 & 1.7k & 1.1k & 9.0k & 3.5k \\
Llama-70B & 659 & 14 & 2043 & 41 & 1.8k & 1.7k & 23.5k & 5.3k \\
\bottomrule
\end{tabular}
\caption{\textbf{The ledger's extractor writes one slot; a flat model rewrites the state.} Output and input tokens per conversation with the tuned prompts, averaged over 30 test items. GPT-OSS-120B's counts include its default reasoning tokens. On single revisions, Gemma-26B's ledger reads more input than its flat prompt because GEPA grew its extractor prompt to 13{,}400 characters.}
\label{tab:cost}
\end{table}

\section{Further Analyses}
\label{app:analyses}

These analyses rescore the saved predictions of Section~\ref{sec:exp} and make no new model calls.

\textbf{Detection.} Table~\ref{tab:detect} reports the premise-applied rate of every single-revision system. With the note, the tuned extractors detect the revision in 95-98\% of items; without it, in 71-89\%.

\textbf{Propagation.} $\Gamma$ removes a dependent instead of setting it to the revised value. Table~\ref{tab:prop} rescores the main single-revision systems with propagation counted as correct. Untuned Flat (plain) removes at most 0.6\% of its dependents: 31-63\% carry the revised value and 32-67\% keep the old one, so its JGA rises from 0.000 to 0.17-0.51. The tuned systems change by at most 0.027 (Llama-70B's retraction prompt), so no single-revision comparison changes its winner. We did not rescore the later turns.

\textbf{Breadth.} Table~\ref{tab:breadth} splits JGA by breadth. On single revisions with the note, every tuned ledger scores 0.02-0.04 lower at breadth 3 than at breadth 2 (0.917-0.944 against 0.954-0.983). The drop is larger in other settings: on restate-then-revert, Gemma-31B's ledger falls from 0.979 to 0.847, and without the note, GPT-OSS-120B's ledger falls to 0.347 at breadth 3.

\begin{table*}[t]
\centering
\footnotesize
\setlength{\tabcolsep}{2pt}
\begin{tabular}{ll|cccccc}
\toprule
 & System & Opus & Sonnet & G-26B & G-31B & GPT-OSS & Llama \\
\midrule
Untuned & Flat (plain) & 0.722 & 0.811 & 0.740 & 0.892 & 0.728 & 0.913 \\
 & Flat (retraction prompt) & 0.743 & 0.808 & 0.692 & 0.871 & 0.665 & 0.587 \\
 & Flat (diff) & 0.751 & 0.844 & 0.725 & 0.868 & 0.635 & 0.638 \\
 & Flat (gold edges) & 0.922 & 0.907 & 0.931 & 0.916 & 0.901 & 0.922 \\
 & LLM + ledger, note & 0.940 & 0.961 & 0.545 & 0.943 & 0.790 & 0.772 \\
 & LLM + ledger, no note & 0.587 & 0.545 & 0.290 & 0.671 & 0.671 & 0.407 \\
 & LLM-inferred edges & -- & -- & 0.784 & 0.946 & 0.910 & 0.838 \\
\midrule
Tuned & Flat (retraction prompt) & 0.922 & 0.919 & 0.793 & 0.790 & 0.835 & 0.823 \\
 & Flat (gold edges) & 0.967 & 0.979 & 0.811 & 0.979 & 0.910 & 0.961 \\
 & LLM + ledger, note & 0.970 & 0.961 & 0.949 & 0.979 & 0.970 & 0.949 \\
 & LLM + ledger, no note & 0.871 & 0.853 & 0.868 & 0.868 & 0.713 & 0.886 \\
 & LLM-inferred edges & -- & -- & 0.829 & 0.916 & 0.784 & 0.895 \\
\bottomrule
\end{tabular}
\caption{\textbf{Detection on single revisions: the share of test items whose predicted premise equals the revised value.} The note names the premise, so detection with the note is close to an extraction check; without it, the extractor must find the revised slot. LLM-inferred edges run on the four open models.}
\label{tab:detect}
\end{table*}

\begin{table*}[t]
\centering
\footnotesize
\setlength{\tabcolsep}{3pt}
\begin{tabular}{ll|cccccc}
\toprule
 & System & Opus-4.6 & Sonnet-4.5 & Gemma-26B & Gemma-31B & GPT-OSS-120B & Llama-70B \\
\midrule
Untuned & Flat (plain) & 0.000 / 0.195 & 0.000 / 0.401 & 0.000 / 0.222 & 0.000 / 0.512 & 0.000 / 0.174 & 0.000 / 0.374 \\
 & Flat (retraction prompt) & 0.090 / 0.099 & 0.114 / 0.117 & 0.449 / 0.476 & 0.150 / 0.240 & 0.198 / 0.222 & 0.249 / 0.284 \\
 & Flat (diff) & 0.108 / 0.117 & 0.129 / 0.141 & 0.470 / 0.536 & 0.287 / 0.365 & 0.231 / 0.254 & 0.296 / 0.335 \\
 & Flat (gold edges) & 0.808 / 0.814 & 0.638 / 0.638 & 0.907 / 0.910 & 0.787 / 0.811 & 0.889 / 0.892 & 0.692 / 0.695 \\
 & LLM + ledger, note & 0.937 / 0.937 & 0.958 / 0.958 & 0.542 / 0.542 & 0.940 / 0.940 & 0.787 / 0.787 & 0.769 / 0.769 \\
\midrule
Tuned & Flat (retraction prompt) & 0.907 / 0.907 & 0.898 / 0.898 & 0.772 / 0.772 & 0.781 / 0.781 & 0.799 / 0.799 & 0.686 / 0.713 \\
 & Flat (gold edges) & 0.967 / 0.967 & 0.976 / 0.976 & 0.811 / 0.811 & 0.976 / 0.976 & 0.910 / 0.910 & 0.952 / 0.952 \\
 & LLM + ledger, note & 0.967 / 0.967 & 0.958 / 0.958 & 0.946 / 0.946 & 0.976 / 0.976 & 0.967 / 0.967 & 0.946 / 0.946 \\
 & LLM + ledger, no note & 0.868 / 0.868 & 0.850 / 0.850 & 0.865 / 0.865 & 0.865 / 0.865 & 0.710 / 0.710 & 0.883 / 0.883 \\
\bottomrule
\end{tabular}
\caption{\textbf{Counting propagation as correct raises untuned Flat (plain) and leaves the tuned systems nearly unchanged.} Single-revision test JGA under $\Gamma$ / JGA when a dependent set to the revised value also counts as correct (independents and the premise must still match). One item whose new value matches the old one under value normalization (test \texttt{22\_00022}) we score strictly.}
\label{tab:prop}
\end{table*}

\begin{table*}[t]
\centering
\footnotesize
\setlength{\tabcolsep}{3pt}
\begin{tabular}{ll|cccccc}
\toprule
 & System & Opus-4.6 & Sonnet-4.5 & Gemma-26B & Gemma-31B & GPT-OSS-120B & Llama-70B \\
\midrule
Single, note & Flat (gold edges) & .95/.98/.94 & .95/.98/.96 & .95/.76/.94 & .95/.98/.96 & .90/.91/.90 & .95/.96/.93 \\
 & LLM + ledger & .95/.98/.94 & .95/.96/.94 & .95/.95/.92 & 1.00/.98/.94 & .95/.98/.94 & .95/.95/.92 \\
\midrule
Single, no note & Flat (retraction prompt) & .90/.91/.89 & .95/.90/.89 & .71/.85/.54 & .52/.84/.67 & .90/.86/.56 & .14/.76/.61 \\
 & LLM + ledger & .95/.92/.67 & .81/.88/.78 & .81/.86/.90 & .90/.92/.67 & .86/.80/.35 & .86/.89/.86 \\
\midrule
Restate, then revert & Flat (fair note) & .95/.98/.96 & .95/.97/.96 & .90/.84/.92 & 1.00/.98/.94 & .86/.87/.92 & .67/.65/.65 \\
 & LLM + ledger & .95/.98/.94 & .95/.96/.94 & .95/.95/.90 & 1.00/.98/.85 & .95/.98/.94 & .71/.90/.90 \\
\midrule
Untuned single & Flat (retraction prompt) & .05/.12/.00 & .10/.15/.00 & .24/.50/.35 & .05/.20/.03 & .29/.24/.03 & .10/.32/.07 \\
\bottomrule
\end{tabular}
\caption{\textbf{JGA by breadth (1/2/3 dependents; 21/241/72 test items).} Tuned prompts unless marked; restate-then-revert reports every-turn JGA. At breadth 1, one item moves JGA by 0.048.}
\label{tab:breadth}
\end{table*}

\textbf{Format drift.} A flat model rewrites every slot, so a reformatted value could cost it JGA. Table~\ref{tab:drift} finds no wrong independent that differs from the gold only in punctuation, spacing, or a trailing qualifier. All such drift sits on the premise, where the comma rule of Appendix~\ref{app:bench} rejects ``London, England'' against the gold ``London England''. The rule costs each tuned gold-edges prompt 5-7 items. Accepting values that differ only in punctuation would also add 5-7 items to each tuned ledger, so no comparison changes.

\textbf{Lenient matching.} Table~\ref{tab:matcher} counts the comparisons that a lenient rule decides. The similarity rule fires 7 times, on two pairs that differ by a leading ``the''. The day-without-month rule fires 111 times; each pairs the same day, and every explicit month in the test gold is March. We found no false match from either rule. Alias folding decides the most comparisons and matters for some systems. Without it, on single revisions with the note, Opus-4.6's tuned flat prompt falls from 0.967 to 0.859, Gemma-26B's from 0.811 to 0.680, Sonnet-4.5's ledger from 0.958 to 0.919, and Llama-70B's ledger from 0.946 to 0.725 (0.892 to 0.686 on restate-then-revert). The gaps of Table~\ref{tab:parity} therefore assume the alias folding that every system receives. Because folding cuts at the first comma, it also accepts three malformed values, such as ``portland, or anyway'' (12 comparisons). The airport rule never fires.

\textbf{Output tokens.} We did not save the raw flat outputs, so we approximate a reasoning-free flat prompt with the predicted states (Table~\ref{tab:floor}). The three states of a restate-then-revert conversation take about 570 bge-m3 tokens as JSON (330 at four characters per token), 18-28\% of the measured flat output. Against that floor, the ledger's extractor writes 9-14$\times$ fewer tokens (5-8$\times$ at four characters per token) for the five models without default reasoning, against 36-52$\times$ for the flat prompts as deployed; GPT-OSS-120B's ledger, which reasons by default, writes more than the floor.

\begin{table*}[t]
\centering
\footnotesize
\setlength{\tabcolsep}{2.5pt}
\begin{tabular}{l|ccc|ccc}
\toprule
 & \multicolumn{3}{c|}{Tuned gold edges} & \multicolumn{3}{c}{Untuned retraction} \\
Model & Failed & Drift only & JGA & Failed & Drift only & JGA \\
\midrule
Opus-4.6 & 11 & 7 & 0.967$\to$0.988 & 304 & 1 & 0.090$\to$0.093 \\
Sonnet-4.5 & 8 & 6 & 0.976$\to$0.994 & 296 & 1 & 0.114$\to$0.117 \\
Gemma-26B & 63 & 5 & 0.811$\to$0.826 & 184 & 3 & 0.449$\to$0.458 \\
Gemma-31B & 8 & 6 & 0.976$\to$0.994 & 284 & 2 & 0.150$\to$0.156 \\
GPT-OSS-120B & 30 & 6 & 0.910$\to$0.928 & 268 & 2 & 0.198$\to$0.204 \\
Llama-70B & 16 & 7 & 0.952$\to$0.973 & 251 & 2 & 0.249$\to$0.254 \\
\bottomrule
\end{tabular}
\caption{\textbf{Format drift costs the tuned gold-edges prompts 5-7 items, all on the premise.} Failed: failed test items. Drift only: failed items whose only error is a premise value that differs from the gold in punctuation or spacing alone (``London, England'' against ``London England''). JGA: as scored $\to$ with those items forgiven. No wrong independent differs from the gold only in punctuation, spacing, or a trailing qualifier.}
\label{tab:drift}
\end{table*}

\begin{table*}[t]
\centering
\footnotesize
\setlength{\tabcolsep}{2pt}
\begin{tabular}{l|r|ccccc}
\toprule
Scored system & Comparisons & Alias & Date wording & Day only & Similarity & Airport \\
\midrule
Single, Flat (gold edges) & 21{,}578 & 81 & 22 & 13 & 3 & 0 \\
Single, LLM + ledger & 21{,}560 & 100 & 21 & 13 & 0 & 0 \\
Restate, Flat (fair note) & 70{,}951 & 123 & 72 & 31 & 4 & 0 \\
Restate, LLM + ledger & 70{,}982 & 338 & 60 & 54 & 0 & 0 \\
\bottomrule
\end{tabular}
\caption{\textbf{How often each lenient rule decides a match.} Comparisons: all slot comparisons behind the scored states, pooled over the six tuned models. Other columns: the comparisons that strict matching (lowercase, no punctuation) rejects and the rule accepts. Date wording: the same date written differently; day only: a day without a month.}
\label{tab:matcher}
\end{table*}

\begin{table*}[t]
\centering
\footnotesize
\setlength{\tabcolsep}{3pt}
\begin{tabular}{l|ccc|cc}
\toprule
 & \multicolumn{3}{c|}{Output tokens per conversation} & \multicolumn{2}{c}{Ratio to ledger} \\
Model & Flat & State JSON & Ledger & Flat & State JSON \\
\midrule
Opus-4.6 & 2{,}594 & 570 & 50 & 51.8 & 11.4 \\
Sonnet-4.5 & 2{,}375 & 568 & 65 & 36.4 & 8.7 \\
Gemma-26B & 2{,}197 & 571 & 44 & 49.9 & 13.0 \\
Gemma-31B & 2{,}164 & 570 & 59 & 36.6 & 9.6 \\
GPT-OSS-120B & 3{,}128 & 568 & 734 & 4.3 & 0.8 \\
Llama-70B & 2{,}043 & 569 & 41 & 49.6 & 13.8 \\
\bottomrule
\end{tabular}
\caption{\textbf{The predicted states alone are 18-28\% of the flat output.} Restate-then-revert, tuned prompts, the 30 conversations of Table~\ref{tab:cost}. Flat and Ledger: measured output tokens. State JSON: the predicted states alone, serialized as JSON and counted with the bge-m3 tokenizer, which approximates a flat prompt that writes no reasoning; bge-m3 is not the tokenizer of the evaluated models.}
\label{tab:floor}
\end{table*}

\section{SGD-RA Examples}
\label{app:examples}

Figure~\ref{fig:examples} shows two training items as a system receives them: an excerpt of the transcript, the revision, and the pre-revision state, with the gold state after the revision and after a plain revert. The premise row is darker; shaded rows are dependents, which $\Gamma$ removes and a revert restores. In the second item the event name stays: it names a venue in the old city but did not copy the city's value, so the value-copy gold keeps it (Section~\ref{sec:problem}).

\begin{figure*}[t]
\begin{examplebox}{Train item 63\_00097: A date that a calendar event copied (breadth 1)}
\raggedright \textsc{user}: Find me something in Santa Clara.\par \textsc{user}: I would like to see Dumbo.\par [\ldots]\par \textsc{user}: I'd like to go on March 2nd.\par \textsc{system}: AMC Mercado 20 has one showing at 5 pm.\par \textsc{user}: Can you add this to my calendar at evening 5?\par \textsc{system}: Is this event occurring at 3111 Mission College Boulevard? What would you like me to call the event?\par \textsc{user}: Add it in as Movie at AMC Mercado 20.\par \textbf{Revision.} Actually, I want to go on the 6th of march instead.\par \textbf{Revert.} Forget what I just said, I'd rather keep March 2nd after all.
\tcblower
\setlength{\tabcolsep}{2.5pt}\renewcommand{\arraystretch}{1.05}
\begin{tabular}{@{}l>{\raggedright\arraybackslash}p{2.25cm}>{\raggedright\arraybackslash}p{1.95cm}>{\raggedright\arraybackslash}p{1.8cm}@{}}
\toprule
Slot & Before & After revision & After revert\\
\midrule
\rowcolor{prembg}{\scriptsize\texttt{Movies\_1-show\_date}} & March 2nd & \textbf{6th of march} & March 2nd\\
\rowcolor{depbg}{\scriptsize\texttt{Calendar\_1-event\_date}} & March 2nd & \textit{removed} & March 2nd\\
{\scriptsize\texttt{Calendar\_1-event\_location}} & 3111 Mission College Boulevard & \textcolor{ink2}{same} & \textcolor{ink2}{same}\\
{\scriptsize\texttt{Calendar\_1-event\_name}} & Movie at AMC Mercado 20 & \textcolor{ink2}{same} & \textcolor{ink2}{same}\\
{\scriptsize\texttt{Calendar\_1-event\_time}} & 5 pm & \textcolor{ink2}{same} & \textcolor{ink2}{same}\\
{\scriptsize\texttt{Movies\_1-location}} & Santa Clara & \textcolor{ink2}{same} & \textcolor{ink2}{same}\\
{\scriptsize\texttt{Movies\_1-movie\_name}} & Dumbo & \textcolor{ink2}{same} & \textcolor{ink2}{same}\\
{\scriptsize\texttt{Movies\_1-show\_time}} & 5 pm & \textcolor{ink2}{same} & \textcolor{ink2}{same}\\
\bottomrule
\end{tabular}
\end{examplebox}

\begin{examplebox}{Train item 68\_00022: A destination that three services copied (breadth 3)}
\raggedright \textsc{user}: I'll be leaving Washington.\par \textsc{user}: I'm headed to New York on March 11th.\par [\ldots]\par \textsc{user}: That's fine. Can you help me find fun things to do while I am there?\par \textsc{user}: I'd like to attend a Concert.\par \textsc{system}: Amber Run Brooklyn is very popular right now and will be at the Warsaw.\par [\ldots]\par \textsc{user}: Yes, I'd like to hear about nearby attractions.\par \textsc{system}: 92nd Street Y is a Performing Arts Venue that you may enjoy.\par [\ldots]\par \textsc{user}: Perfect. Can you help me find a rental house nearby?\par \textbf{Revision.} actually, about the bus - i want to go to los angeles instead of new york\par \textbf{Revert.} Actually, never mind the change. Keep it at New York.
\tcblower
\setlength{\tabcolsep}{2.5pt}\renewcommand{\arraystretch}{1.05}
\begin{tabular}{@{}l>{\raggedright\arraybackslash}p{2.25cm}>{\raggedright\arraybackslash}p{1.95cm}>{\raggedright\arraybackslash}p{1.8cm}@{}}
\toprule
Slot & Before & After revision & After revert\\
\midrule
\rowcolor{prembg}{\scriptsize\texttt{Buses\_1-to\_location}} & New York & \textbf{Los Angeles} & New York\\
\rowcolor{depbg}{\scriptsize\texttt{Events\_2-city}} & New York & \textit{removed} & New York\\
\rowcolor{depbg}{\scriptsize\texttt{Hotels\_2-where\_to}} & New York & \textit{removed} & New York\\
\rowcolor{depbg}{\scriptsize\texttt{Travel\_1-location}} & New York & \textit{removed} & New York\\
{\scriptsize\texttt{Buses\_1-from\_location}} & Washington & \textcolor{ink2}{same} & \textcolor{ink2}{same}\\
{\scriptsize\texttt{Buses\_1-leaving\_date}} & March 11th & \textcolor{ink2}{same} & \textcolor{ink2}{same}\\
{\scriptsize\texttt{Buses\_1-leaving\_time}} & 8:20 am & \textcolor{ink2}{same} & \textcolor{ink2}{same}\\
{\scriptsize\texttt{Events\_2-event\_name}} & Amber Run Brooklyn & \textcolor{ink2}{same} & \textcolor{ink2}{same}\\
{\scriptsize\texttt{Events\_2-event\_type}} & Music & \textcolor{ink2}{same} & \textcolor{ink2}{same}\\
\bottomrule
\end{tabular}
\end{examplebox}
\caption{\textbf{Two SGD-RA training items.} Left: transcript excerpt ([\ldots]: omitted turns), the revision, and the revert turn of the later-turn scenario. Right: the pre-revision state and the gold state after each user turn; ``same'' marks an unchanged value.}
\label{fig:examples}
\end{figure*}
\end{document}